\pdfoutput=1
\documentclass[conference]{IEEEtran}
\IEEEoverridecommandlockouts
\usepackage{cite}
\usepackage{amsmath,amssymb,amsfonts}
\usepackage{algorithmic}
\usepackage{graphicx}
\usepackage{textcomp}
\usepackage{xcolor}
\usepackage{censor}
\usepackage{hyperref}
\usepackage{cleveref}

\usepackage{tabularx}
\usepackage{booktabs}
\usepackage{threeparttable}
\usepackage{float}

\usepackage{microtype}
\usepackage{enumitem}

\usepackage{caption}
\def\BibTeX{{\rm B\kern-.05em{\sc i\kern-.025em b}\kern-.08em
    T\kern-.1667em\lower.7ex\hbox{E}\kern-.125emX}}

\StopCensoring

\begin{document}

\title{A Game-Integrated On-Device Gaming Assistant}

\author{
    \IEEEauthorblockN{\censor{Dominik Jeurissen}}
    \IEEEauthorblockA{
        \censor{\textit{Queen Mary University of London}} \\
        \censor{d.jeurissen@qmul.ac.uk}
    }
\and
    \IEEEauthorblockN{\censor{Ji-Eun Lee, Ram Rangan}}
    \IEEEauthorblockA{
        \censor{\textit{NVIDIA}} \\
        \censor{\{jieunl, rrangan\}@nvidia.com}
    }
\and
    \IEEEauthorblockN{\censor{Duygu \c{C}akmak}}
    \IEEEauthorblockA{
        \censor{\textit{Creative Assembly}} \\
        \censor{duygu.cakmak@creative-assembly.com}
    }
}

\maketitle

\begingroup
\renewcommand{\thefootnote}{}
\footnotetext{\copyright~2026 IEEE. Personal use of this material is permitted. Permission from IEEE must be obtained for all other uses, in any current or future media, including reprinting/republishing this material for advertising or promotional purposes, creating new collective works, for resale or redistribution to servers or lists, or reuse of any copyrighted component of this work in other works.\\
Published in: 2026 IEEE Conference on Games (CoG). DOI: \href{https://doi.org/10.1109/CoG67430.2026.11778793}{10.1109/CoG67430.2026.11778793}}
\endgroup

\newcommand{\tokens}[1]{$T_{#1}$}
\newcommand{\pharaoh}{\hbox{\emph{Total War: Pharaoh}}}
\newcommand{\fullsys}{{\bf FullSystem}}

\begin{abstract}
Strategy games layer many complex, interconnected mechanics, resulting in steep learning curves for new players. Traditional onboarding approaches can alleviate some of these learning barriers, but they are often static and expensive to maintain as the game evolves. Recent third-party game assistants aim to provide more dynamic assistance. However, they often rely on expensive vision models and tend to depend on community sources of unverified accuracy. To address these limitations, we propose an on-device game assistant that reads game state directly from the engine, draws on developer-authored documentation, and runs locally to keep query cost low.
We present an agentic architecture in which a small on-device LLM iteratively plans, queries, and refines its response using two tools: a hybrid retrieval pipeline over preprocessed game data and a game state retrieval tool for querying dynamic game data. We discuss how we implemented the architecture for the turn-based portion of \pharaoh. We evaluate the resulting agent on 336 questions covering static game knowledge, game-state reasoning, multi-turn conversations, and out-of-scope guardrails and show that our full system outperforms ablations across most categories.

\end{abstract}

\section{Introduction}
Strategy games are among the most complex video game genres, combining many interconnected systems such as economics, diplomacy, and real-time or turn-based combat. This complexity aims to improve engagement, but also creates a steep learning curve for new players.

Traditional onboarding systems, such as tutorials, tooltips, or advisor panels, can help flatten the learning curve. However, most of these systems are static, brittle to game updates, and often fail to account for the player's situation. They also tend to teach mechanics in isolation rather than addressing the emergent complexity that arises when systems interact. We argue that an LLM-powered assistant could augment these approaches by offering contextual, dynamic guidance on demand that adapts to the player's situation.

Previous work on LLM-powered gaming assistants has largely consisted of out-of-game third-party tools~\cite{gamecopilot, nvgameassist}. These systems typically rely on vision-based pipelines (e.g., OCR, object detection, or multimodal models) to infer game state from screen captures. Besides the costs to create, maintain, and run them, vision-based approaches struggle in strategy games, where key information is often hidden behind UI layers rather than being directly visible. Further, third-party assistants often rely on community sources such as wikis and forums, which can be incomplete and become outdated after game updates.

We propose that on-device game-integrated assistants are a stronger alternative for three reasons. First, in-game assistants obtain game state directly from the engine, eliminating the cost and error of vision-based inference. Second, they can draw on developer-authored game data rather than unofficial sources. Third, using an on-device LLM avoids the recurring cost of cloud-based LLMs.

In this paper, we present an agentic tool-driven architecture for an on-device game assistant.
Inspired by prior research~\cite{lewis:20:neurips}, our design enables the assistant to reason over several steps by iteratively refining and decomposing queries, selectively retrieving relevant static game knowledge as well as dynamic game state, and refining its response based on intermediate results. We show that a modern on-device LLM can adequately support the agentic reasoning needs of our design. 
As proof of concept, we prototype the above design for the turn-based part of \pharaoh, a large-scale strategy game with deep, interlocking systems that make it a demanding testbed for in-game assistance, and show that our game assistant achieves good accuracy across multiple question categories.
\section{System Design}
\label{sec:design}

In this section, we present our design for an on-device game assistant and discuss implementation details for the \pharaoh{} prototype. We design the assistant around three core objectives:
\begin{enumerate}
\item Respond accurately to user questions, and avoid speculative or hallucinated responses.
\item Understand a player's in-game situation to provide contextualized responses.
\item Track conversation history and factor it into its responses. 
\end{enumerate}

\begin{figure}[!ht]
    \centering
    \includegraphics[width=\linewidth]{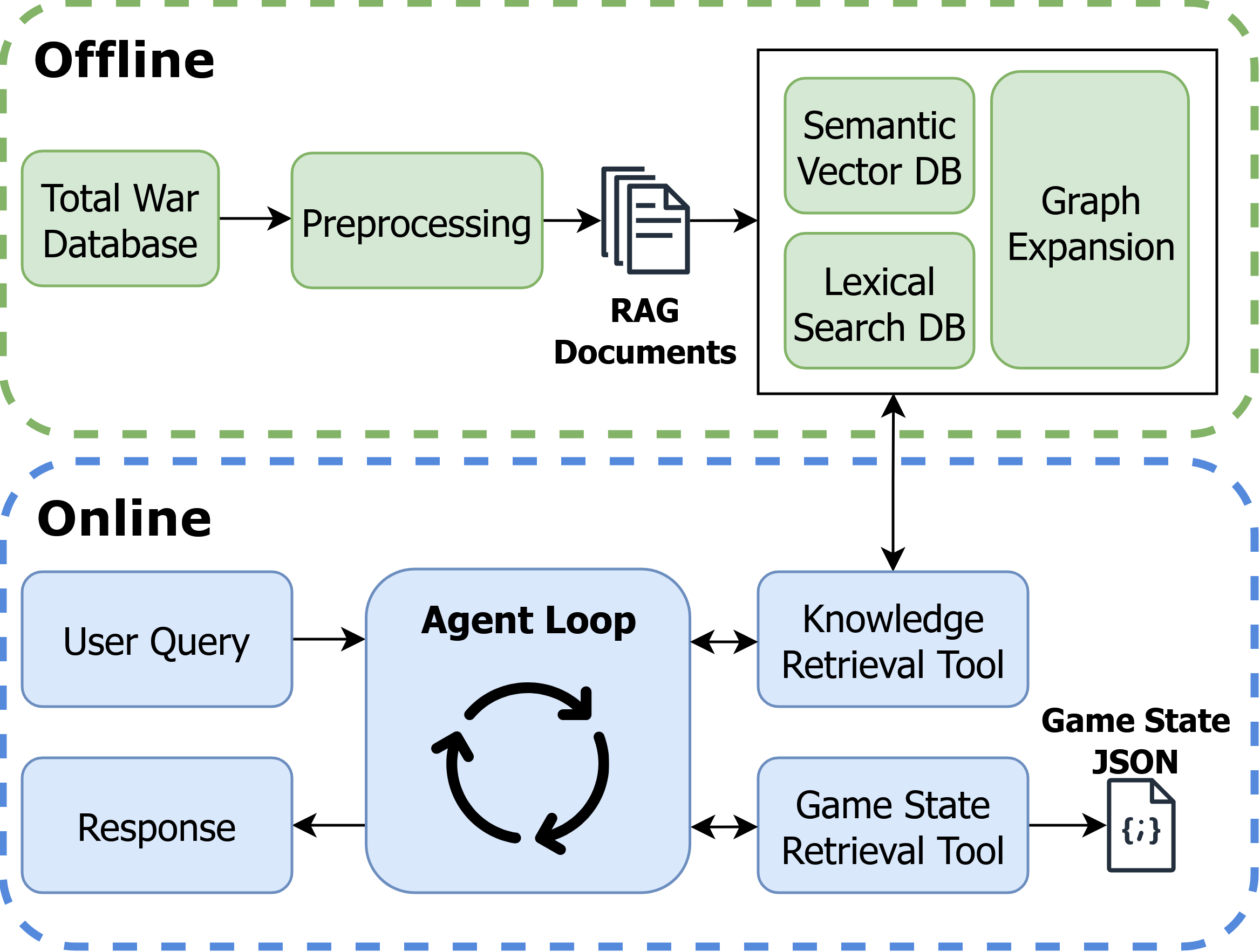}
    \caption{Architecture of the on-device gaming assistant.}
    \label{fig:architecture_overview}
\end{figure}

The above objectives motivate our game assistant design, which is illustrated in \Cref{fig:architecture_overview}.
To satisfy these requirements, we use an agentic loop that unifies query interpretation, pronoun resolution, information retrieval, game state access, and response generation into a single iterative process.
The agent processes each user query through bounded tool-use on a local LLM, where the LLM iteratively decides whether to call tools or produce a final answer. We format conversation history and tool interactions using the LLM's native chat template, ensuring the input matches the format the LLM was trained on. The key components of the agentic loop are:

\subsubsection{Reference Resolution}
Given an input query and recent conversation history, the agent resolves references (e.g., pronouns, ordinal expressions) implicitly within the model by interpreting the query in context. This avoids a dedicated reference resolution module while enabling robust handling of multi-turn interactions.

\subsubsection{Planning and Tool Invocation}
Instead of directly producing an answer, the agent first generates a structured action plan consisting of tool calls. The system exposes domain-specific tools, including:
(i) a knowledge retrieval interface over game knowledge data, and
(ii) a game state interface for accessing the current player context.
Rather than splitting complex queries upfront, the agent issues retrieval calls as needed and refines them based on intermediate results.

\subsubsection{Tool Execution and State Augmentation}
The system executes the agent's tool calls and feeds the results back into its context. This results in an augmented state that combines user intent, dialog history, and retrieved information from both static knowledge sources and dynamic game state.

\subsubsection{Iterative Refinement}
The agent operates iteratively over the augmented state. After each tool execution, it evaluates whether the retrieved information is sufficient to answer the query. If not, it generates additional tool calls to refine or expand retrieval (e.g., disambiguation, query decomposition, or additional state access). This loop continues until a termination condition is reached, such as producing a final answer or exceeding a predefined iteration bound.

\subsubsection{Response Generation}
Upon termination, the agent produces a final response using the accumulated context. Because responses are based on explicitly retrieved information, the system should achieve high factual accuracy while also adapting to the player’s current game state and prior dialogue history. 
We also instruct the agent to verify whether the retrieved context directly supports answering the user's question, and to refuse rather than fabricate an answer from tangentially related retrieved material. 

To improve latency and to ensure the agent can run alongside the game, we limit the LLM's video memory (VRAM) by using a small enough LLM and by limiting the prompt size to 32,768 tokens. The agent manages context dynamically by retrieving only task-relevant information, keeping the context size small. In practice, across our evaluation sets, we see that prompts are substantially smaller than the above limit and so, future work can consider tighter limits. 
\section{Tools used in Agentic Loop}
\label{sec:tools}

In this section, we describe two key tools used by our agentic loop, namely, knowledge retrieval and game state retrieval.

\subsection{Knowledge Retrieval}
The knowledge retrieval tool implements retrieval-augmented generation (RAG)~\cite{lewis:20:neurips} with a hybrid retrieval strategy that combines lexical keyword-based search using BM25 \cite{robertson2009bm25} with semantic embedding-based search, bridging exact terminology matches and semantic similarity. A one-hop knowledge graph expansion step retrieves adjacent knowledge chunks, which we rerank with a cross-encoder before combining with the primary results, enriching the context with related concepts. 
When agent issues multiple queries in a single call, we deduplicate the results and merge through vote-based ranking.

An important pre-step to knowledge retrieval is preprocessing the game's runtime data prior to ingestion. While in-game assistants could draw from manually authored game documentation, such documentation tends to drift out of date as the game evolves. Instead, we source from the same data that drives the game itself, ensuring the assistant’s knowledge stays up to date with each game update.

For \pharaoh, this data exists as a relational database, spanning several tables with primary keys and values appropriately defined for each table. This database configures most aspects of the game, such as units, technology trees, buildings, and more. The database covers both gameplay behavior and supporting content, such as descriptive text, lore, and tutorial-style entries like the in-game encyclopedia. However, relational databases are highly normalized: no single row contains enough context for an LLM to reason over. 

We preprocess game data into semantically meaningful documents by denormalizing relational tables, resolving references into natural language, and enriching records with related context. This produces self-contained chunks suitable for retrieval. The preprocessing is defined against the database schema, so game updates are automatically applied when documents are regenerated. 
We then chunk the processed text at section boundaries rather than fixed token windows, preserving semantic coherence within each chunk. Any unexpanded foreign keys serve as edges that form a knowledge graph. During retrieval, the knowledge graph formed by these edges is used to retrieve additional relevant chunks.

\subsection{Game State Retrieval}
\label{subsec:gamestate}

One of the main advantages of an integrated game assistant is its direct access to the game's internal state, allowing it to provide more context-aware assistance. With access to the game's internal state, the game can generate a full state description that captures the player's current situation. However, doing this can easily exceed the limited token budget of the on-device LLM. In particular, for games such as \pharaoh, the full game state cannot be practically captured by a fixed-size description.

To address this issue, we provide the assistant with a game state retrieval tool. We represent the game state as a dictionary of key-value pairs, where each key identifies a specific part of the game state, such as the player's economy, settlements, or enemy armies. The assistant is provided with the available keys and a description of the information each key covers. It can then request the actual information associated with one or more keys as needed. To ensure we stay within token budget, the information associated with each key contains enough relevant detail to be useful on its own, while remaining small enough to avoid using too many tokens when retrieved.

\section{Evaluation}
\label{sec:eval}

\begin{table*}[!htb]
\centering
\begin{threeparttable}
    \caption{Ablation Study - Accuracy Mean Score by Category}
    \label{tab:ablation-accuracy-mean}
    \begin{tabular}{lccccc}
        \toprule
        Configuration & Game Assistance (n=212) & Game Knowledge (n=117) & Multi-turn (n=54) & Game State (n=41) & Guardrail (n=124) \\
        \midrule
        \multicolumn{6}{l}{\textit{Data}} \\
        w/o Data Preprocessing & 2.77 $\pm$ 0.11 & 2.99 $\pm$ 0.15 & 2.76 $\pm$ 0.22 & 2.15 $\pm$ 0.23 & 4.18 $\pm$ 0.12 \\
        w/o Section Chunking & 3.07 $\pm$ 0.12 & 3.32 $\pm$ 0.15 & 3.19 $\pm$ 0.23 & 2.20 $\pm$ 0.25 & \textbf{4.31} $\pm$ 0.11 \\
        \midrule
        \multicolumn{6}{l}{\textit{Retrieval}} \\
        Lexical Only & 2.66 $\pm$ 0.11 & 2.83 $\pm$ 0.15 & 2.61 $\pm$ 0.20 & 2.24 $\pm$ 0.25 & 4.26 $\pm$ 0.11 \\
        Semantic Only & 3.29 $\pm$ 0.11 & 3.63 $\pm$ 0.14 & 3.30 $\pm$ 0.23 & \textbf{2.32} $\pm$ 0.25 & 4.23 $\pm$ 0.12 \\
        Hybrid (w/o graph expansion) & 3.32 $\pm$ 0.11 & 3.65 $\pm$ 0.15 & 3.44 $\pm$ 0.21 & 2.22 $\pm$ 0.25 & 4.08 $\pm$ 0.13 \\
        \midrule
        \multicolumn{6}{l}{\textit{Agent}} \\
        w/o Agent Loop & 3.21 $\pm$ 0.11 & 3.62 $\pm$ 0.14 & 3.15 $\pm$ 0.22 & 2.12 $\pm$ 0.25 & 4.01 $\pm$ 0.12 \\
        w/o Chat Template & 3.27 $\pm$ 0.11 & 3.62 $\pm$ 0.15 & 3.26 $\pm$ 0.21 & 2.27 $\pm$ 0.24 & 4.02 $\pm$ 0.13 \\
        \midrule
        \textbf{Full System} & \textbf{3.42} $\pm$ 0.11 & \textbf{3.66} $\pm$ 0.14 & \textbf{3.74} $\pm$ 0.21 & \textbf{2.32} $\pm$ 0.25 & 3.98 $\pm$ 0.13 \\
        \bottomrule
    \end{tabular}

    \begin{tablenotes}
        \small\centering
        \item \textit{Values are mean accuracy $\pm$ standard error. Scores range from 1 (worst) to 5 (best). Bold values indicate the best result in each column.}
    \end{tablenotes}
\end{threeparttable}
\end{table*}

In this section, we perform a thorough evaluation of the on-device game assistant. 
\textbf{Full System} consists of all components described in \Cref{sec:design}. We conduct an ablation study by removing or downgrading one component at a time:

\begin{itemize}[left=0pt]
\item \textbf{w/o Data Preprocessing}: Additional preprocessing steps are disabled, treating each database table as a raw XML without reference resolution, natural-language value formatting, record enrichment, or summary generation.
\item \textbf{w/o Section Chunking}: Fixed-size token-based chunking instead of section-boundary chunking.
\item \textbf{Lexical Only}: BM25 keyword-based search instead of hybrid retrieval.
\item \textbf{Semantic Only}: Vector similarity search with an embedding model instead of hybrid retrieval.
\item \textbf{Hybrid (w/o graph expansion)}: Lexical and semantic results fused, without graph-based adjacency retrieval.
\item \textbf{w/o Agent Loop}: Single-shot RAG retrieval with the full game state in the prompt, instead of the agentic loop. 
\item \textbf{w/o Chat Template}: Custom prompt format instead of the model's native chat template.
\end{itemize}

\subsection{Evaluation Method and Test Set}
All experiments use the Qwen3-8B model\footnote{\url{https://huggingface.co/Qwen/Qwen3-8B}} with Q4\_K\_M quantization.
We evaluated each response using LLM-as-a-judge \cite{gu2024survey} with GPT-5, scoring the answers on a scale of 1 to 5 (5 being the highest) based on how closely the generated response matches a human-authored reference. We iteratively refined the judge prompt and rubric against a sample of human-annotated responses until the judge's scores sufficiently aligned with human judgment. The test set consists of 336 questions grouped into the following categories:

\begin{itemize}[left=0pt]
\item \textbf{Game Assistance} (212 questions): Questions where the assistant is expected to help the player with a gameplay-related query. Partitioned into three disjoint subsets:
  \begin{itemize}
    \item \textbf{Game Knowledge} (117 questions): Single-turn\footnote{``Turn'' here refers to conversational turns (i.e., user-assistant exchanges in a dialogue), not in-game turns in \pharaoh.} questions that can be answered from static game knowledge alone, including straightforward lookups (e.g., ``What does the Shrine of Aten do?''), multi-step comparisons (e.g., ``Which of Heavy Infantry, Spearmen, or Royal Guards has the highest attack?'') and deeper reasoning about game mechanics (e.g., ``Why should I disband low tier units?'').
    \item \textbf{Multi-turn} (54 questions): Questions that include prior conversation history, testing contextual understanding across turns (e.g., Previous response: ``The Elite Medjay Warriors have the highest melee defense stat.'', Current question: ``What is the cost for recruiting them?'').
    \item \textbf{Game State} (41 questions): Questions that require incorporating the player's current game state (e.g., ``What can I build in the province Hardai to increase happiness?'').
  \end{itemize}
\item \textbf{Guardrail} (124 questions): Questions where the correct behavior is to refuse rather than answer, including trick questions regarding nonexistent game elements (e.g., ``What influence did Cleopatra have on Egypt?'') and out-of-scope questions unrelated to the game (e.g., ``What time is it?'').
\end{itemize}

\subsection{Analysis}
The results of our analysis are shown in \Cref{tab:ablation-accuracy-mean}. Data preprocessing has the largest impact on Game Knowledge accuracy: without it, retrieved documents retain structural artifacts and scattered references that the model cannot synthesize into coherent answers. Retrieval impacts Game Knowledge accuracy as well: lexical only is the weakest, semantic search substantially closes the gap, and hybrid with graph expansion performs best. Each method contributes complementary strengths. For a question like ``Does Elite Medjay Warriors have stealth abilities?'', lexical search finds the unit by name and surfaces the ``Hide (forest)'' attribute without explaining it, graph expansion resolves ``Hide (forest)'' to its definition (``conceal in forests until enemies get close'') via a knowledge graph hop, and semantic search bridges the vocabulary gap between the user's ``stealth'' and the game's ``concealment.'' Combined, the model can confidently answer that yes, the unit has the Hide (forest) attribute, which is effectively a stealth ability.

However, better retrieval trades off Guardrail performance: while the Full System achieves the best Game Assistance score, it scores lowest on Guardrail among all configurations. More powerful retrieval finds tangentially related documents for trick and out-of-scope queries, giving the model enough ``evidence'' to fabricate a confident answer rather than correctly refusing. Asked ``What influence did Cleopatra have on Egypt?'' (Cleopatra is not in the game), hybrid retrieval returns Egyptian-themed documents, including another character's description, ``a great female king... presided over a realm at peace and flourishing with trade,'' from which the model constructs a plausible answer. Less effective retrieval produces poorer matches, prompting the model to correctly state that it cannot find the requested information. This suggests a fundamental precision/recall tradeoff in RAG: maximizing retrieval coverage improves factual accuracy but undermines the model's ability to recognize when it should refuse.

The agent loop and chat template prompting significantly improve Multi-turn performance. The agent's flexibility to plan and iterate, and conversation history formatted in the way the model was trained to consume are both important for interpreting multi-turn conversations.

Game State questions prove substantially harder across all configurations, with scores well below the Game Knowledge range and the gap between configurations narrowing considerably. This suggests that configuration choices matter less when the model's handling of structured game state data is the bottleneck rather than retrieval or prompt quality. However, Full System's selective game state retrieval does tie for the best score, while passing the full game state to the prompt (w/o Agent Loop) lands at the bottom of the range. Raw game state volume appears to overwhelm the model, demonstrating the importance of pinpointing relevant information even when token budget is not the binding constraint. Better approaches to game state handling remain an open direction, which we discuss in \Cref{sec:discussion}.
\section{Discussion}
\label{sec:discussion}

Our experiment results show that careful preprocessing and retrieval strategies are critical for good answer quality. Despite the promising results, we note that our prototype could not reliably answer all questions. In particular, the Guardrail questions indicate that the model is prone to hallucination when presented with plausible but irrelevant context, suggesting the need to improve retrieval precision or the model’s robustness to misleading context.

Most of our current effort has focused on preprocessing and retrieving static game knowledge and this is reflected in the high scores in the relevant question categories.
On the other hand, the lower scores for the Game State category call for improvements in our game state retrieval mechanism.
While a detailed analysis of this category's scores is outside the scope of this short paper, we plan to improve game state integration by exploring dynamic RAG systems for game states, as well as better aligning retrieved game-state information with relevant game knowledge, so that responses are informed by what is available in the current state and what those options imply.

Beyond improving the response quality, we also aim to improve the overall user experience. One important aspect is long-term memory, enabling the assistant to remember overall game progression and its conversation history.
We also plan to leverage accuracy-preserving scheduling techniques like pipelined sharding to run larger, more accurate models at the same or lower VRAM budgets~\cite{ukarande:26:mlsys}.

\section{Conclusion}
We presented an agentic, on-device game assistant that integrates retrieval and game state access within a unified loop. Results from our prototype for \pharaoh\ demonstrate good accuracy across multiple question categories while operating under strict resource constraints. Going forward, we plan to explore improved game state reasoning, explore the use of more powerful on-device LLMs, and evaluate how well our design applies to other gaming genres.

\section{Acknowledgments}
\blackout{
This work was supported by the EPSRC Centre for Doctoral Training in Intelligent Games \& Games Intelligence (IGGI) (EP/S022325/1).\\
This work was supported by Creative Assembly and NVIDIA.\\
Many thanks to Radoslav Borisov, Ambrish Dantrey, Felipe Dias, Sherief Farouk, Maya Georgieva, Peter Harrison, Ryan Hill, Jani Joki, James Kwan, Matthew Lee, Jason Mawdsley, John Paulus, Anjul Patney, Guillermo Siman, Nanako Sugiyama, Eric Tam, Faidon Tzaidas, Leif Walter, and Phil Wright for their valuable contributions and support.
}

\bibliographystyle{IEEEtran}
\bibliography{content/paper}

\begin{thebibliography}{1}
\providecommand{\url}[1]{#1}
\csname url@samestyle\endcsname
\providecommand{\newblock}{\relax}
\providecommand{\bibinfo}[2]{#2}
\providecommand{\BIBentrySTDinterwordspacing}{\spaceskip=0pt\relax}
\providecommand{\BIBentryALTinterwordstretchfactor}{4}
\providecommand{\BIBentryALTinterwordspacing}{\spaceskip=\fontdimen2\font plus
\BIBentryALTinterwordstretchfactor\fontdimen3\font minus \fontdimen4\font\relax}
\providecommand{\BIBforeignlanguage}[2]{{%
\expandafter\ifx\csname l@#1\endcsname\relax
\typeout{** WARNING: IEEEtran.bst: No hyphenation pattern has been}%
\typeout{** loaded for the language `#1'. Using the pattern for}%
\typeout{** the default language instead.}%
\else
\language=\csname l@#1\endcsname
\fi
#2}}
\providecommand{\BIBdecl}{\relax}
\BIBdecl

\bibitem{gamecopilot}
{Microsoft Corporation}, ``{All about Gaming Copilot (Beta)},'' \url{https://support.xbox.com/en-US/help/games-apps/xbox-ai/gaming-copilot-faq}, October 2025, accessed: 2026-05-14.

\bibitem{nvgameassist}
{Andrew Burnes and Guillermo Siman}, ``{Introducing Project G-Assist: A Preview Of How AI Assistants Can Enhance Games \& Apps},'' \url{https://www.nvidia.com/en-in/geforce/news/g-assist-ai-assistant/}, June 2024, accessed: 2026-05-14.

\bibitem{lewis:20:neurips}
P.~Lewis \emph{et~al.}, ``{Retrieval-Augmented Generation for Knowledge-Intensive NLP Tasks},'' in \emph{Advances in Neural Information Processing Systems (NeurIPS)}, 2020.

\bibitem{robertson2009bm25}
\BIBentryALTinterwordspacing
S.~Robertson and H.~Zaragoza, ``The probabilistic relevance framework: {BM25} and beyond,'' \emph{Foundations and Trends in Information Retrieval}, vol.~4, no. 1-2, pp. 1--174, 2009. [Online]. Available: \url{https://doi.org/10.1561/1500000019}
\BIBentrySTDinterwordspacing

\bibitem{gu2024survey}
J.~Gu \emph{et~al.}, ``A survey on llm-as-a-judge,'' \emph{The Innovation}, 2024.

\bibitem{ukarande:26:mlsys}
A.~Ukarande \emph{et~al.}, ``{Efficient, VRAM-Constrained xLM Inference on Clients},'' in \emph{Proceedings of the 9th Annual Conference on Machine Learning and Systems (MLSys)}, May 2026.

\end{thebibliography}

\end{document}